\documentclass[letterpaper]{article} 
\usepackage{aaai2027}  
\usepackage[hyphens]{url}  
\usepackage{graphicx} 
\usepackage{natbib}  
\usepackage{caption} 
\usepackage{algorithm}
\usepackage{algorithmic}

\usepackage{newfloat}
\usepackage{listings}
\DeclareCaptionStyle{ruled}{labelfont=normalfont,labelsep=colon,strut=off} 
\floatstyle{ruled}
\newfloat{listing}{tb}{lst}{}
\floatname{listing}{Listing}

\usepackage{booktabs}
\usepackage{dsfont}

\usepackage{amsmath}
\usepackage{amsfonts}
\usepackage{booktabs}
\usepackage[table]{xcolor}
\usepackage{enumitem}
\usepackage{subcaption}
\usepackage{multirow}

\title{Cross-Path Sub-Hierarchy Decoding with Negative Supervision\\ for Hierarchical Text Classification}
\author{
    SangHun Im\textsuperscript{\rm 1},
    Suyeon Cho\textsuperscript{\rm 1},
    Gibaeg Kim\textsuperscript{\rm 2}\footnote{This work was conducted in a personal capacity and is independent of the author's professional responsibilities at AITRICS.},
    Heung-Seon Oh\textsuperscript{\rm 1}\corresponding
}
\affiliations{
    \textsuperscript{\rm 1}School of Computer Science and Engineering, Korea University of Technology and Education, 
    \textsuperscript{\rm 2}AITRICS\\
    tkrhkshdqn@koreatech.ac.kr, chosy0807@koreatech.ac.kr, gb.kim@aitrics.com, ohhs@koreatech.ac.kr
}

\begin{document}

\maketitle

\begin{abstract}
Hierarchical Text Classification (HTC) assigns documents to labels organized in a tree- or DAG-structured hierarchy. Recent sub-hierarchy generation approaches improve scalability by operating on document-specific sub-hierarchies, but ancestor-only designs restrict cross-path interaction, confine training to positive-only supervision, and prevent contrastive learning with hierarchy-grounded negatives. We propose HiCroN, a scalable hierarchy decoder that relaxes this design through a cross-path mask, curriculum negative sampling with positive path masking, and a dual-space structural contrastive objective. Experiments on three HTC benchmarks show that HiCroN achieves strong performance among the compared methods under both encoder-decoder and decoder-only settings.
\end{abstract}

\begin{links}
    \link{Code}{https://github.com/SangHunIm/HTC-HiCroN}
\end{links}

\section{Introduction}
\label{sec:1}

Hierarchical Text Classification (HTC) assigns documents to one or more labels organized in a tree- or DAG-structured hierarchy, which may contain thousands of categories. HTC is important in applications such as news categorization \cite{Data-NYT,Data-RCV1v2}, legal document tagging \cite{Data-EURLEX57K}, and medical coding \cite{Data-BioASQ-Task10a,Data-ICD-10}. A key challenge in HTC is to effectively model label dependencies and incorporate this structure into text representations. 

A common solution is a  dual-encoder paradigm \cite{DE-HPT,DE-HierVerb,DE-HILL,DE-HJCL,DE-KHTC,DE-HGCLR,DE-HiAGM,DE-HiTIN,DE-HyILR,DE-HiMatch,DE-HTCInfoMax,DE-HALB,DE-HBGL,DE-HiSR,DE-hydra}, which combines a text encoder with a graph-based structure encoder over the full label hierarchy. However, the structure encoder scales at least linearly with hierarchy size (i.e., total number of labels), limiting its applicability to large hierarchies. To overcome this bottleneck, recent methods reformulate HTC as a sequence-generation problem \cite{SG-HBM,SG-HiDEC,SG-HiGen,SG-Seq2Tree,SG-PAAM-HiA-T5,SG-RADAr}, producing labels autoregressively with encoder-decoder architectures and thereby decoupling training and inference costs from hierarchy size. Among these methods, HiDEC \cite{SG-HiDEC} is a representative sub-hierarchy generation approach that improves scalability by operating on document-specific sub-hierarchies rather than the full label space. It trains a decoder to generate a target sequence obtained by linearizing the document-specific sub-hierarchy induced by the gold label paths and uses an ancestral attention mask that restricts each label’s attention to its root-to-label path.

\begin{figure}[t]
  \centering
  \includegraphics[width=0.8\columnwidth]{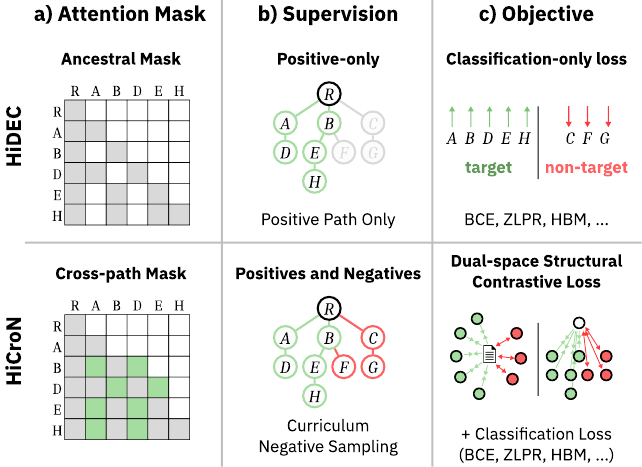}
  \caption{Comparison between HiDEC and HiCroN. By relaxing HiDEC’s ancestor-only design, HiCroN introduces a cross-path mask (left), curriculum negative sampling with positive path masking (center), and dual-space structural contrastive learning (right).}
  \label{fig:1}
\end{figure}

Despite its scalability, HiDEC’s ancestor-only design imposes three limitations. First, the \textit{ancestral mask} causes cross-path information isolation: labels on parallel paths cannot directly interact, making cross-path co-occurrences difficult to learn. This is particularly problematic for multi-path datasets: 62.90\% and 99.43\% of documents in NYT \cite{Data-NYT} and EURLEX57K \cite{Data-EURLEX57K} are annotated with multi-path labels. Second, the same design leads to \textit{positive-only supervision}: training is performed only on gold sub-hierarchies, so the model is never exposed to structurally plausible but incorrect labels. Third, because no negative labels are available in gold sub-hierarchies, the learning objective remains \textit{classification-only}, preventing the model from exploiting contrastive learning, which has been shown to improve label representations in HTC \cite{DE-HGCLR,DE-HJCL,DE-HyILR}. 

To address these limitations, we propose \textbf{HiCroN}\footnote{\textbf{Hi}erarchical \textbf{Cro}ss-path decoder with \textbf{N}egative supervision}, a scalable hierarchy decoder that relaxes the ancestor-only design along three dimensions: attention, supervision, and objective, as shown in Figure~\ref{fig:1}. Our key observation is that relaxing the ancestral attention constraint expands both interaction and supervision spaces. First, we replace the ancestral mask with a \textit{cross-path mask} that allows each label to attend to all labels at or above its hierarchical depth within the sub-hierarchy. This enables interaction across parallel paths without introducing a full-hierarchy encoder. Second, because the relaxed mask leads to a train-inference discrepancy in which the predicted sub-hierarchies may include erroneous negative paths and omit parts of the true positive paths, we introduce \textit{curriculum negative sampling with positive path masking}. This strategy augments gold sub-hierarchies with root-reachable negative paths and simulates contexts with partially observed positive paths during training. Third, the resulting negatives enable a \textit{dual-space structural contrastive objective}, which aligns document representations with label representations in the document-hierarchy space and aligns root-conditioned hierarchy representations with positive path labels in the intra-hierarchy space.

HiCroN is built on an autoregressive sub-hierarchy generation framework and can therefore be instantiated with both encoder-decoder and decoder-only backbones. This extends scalable HTC generation beyond prior encoder-decoder formulations and examines its compatibility with decoder-only LLMs. Experiments on three HTC benchmarks show that HiCroN achieves strong performance among the compared methods under both backbone settings.

The contributions of this paper are as follows.
\begin{itemize}
    \item We identify a shared ancestor-only bottleneck in HiDEC, showing that its ancestral mask restricts cross-path interaction, confines training to positive-only supervision, and prevents contrastive learning with hierarchy-grounded negatives.
    \item We propose HiCroN, which integrates a cross-path mask, curriculum negative sampling with positive path masking, and dual-space structural contrastive learning in a scalable sub-hierarchy generation framework. 
    \item We demonstrate the effectiveness of HiCroN under both encoder-decoder and decoder-only settings on three HTC benchmarks.
\end{itemize}

\section{Related Work}
\label{sec:2}

\subsection{Dual-encoder Approaches} A dominant line of HTC research adopts a dual-encoder paradigm, pairing a text encoder with a graph-based structure encoder over the full label hierarchy \cite{DE-HPT,DE-HILL,DE-HJCL,DE-KHTC,DE-HGCLR,DE-HiAGM,DE-HiTIN,DE-HyILR,DE-HiMatch,DE-HierVerb,DE-HTCInfoMax, DE-HALB, DE-HBGL, DE-HiSR, DE-hydra}. These methods improve label-aware representation learning by explicitly encoding hierarchical label dependencies. However, their computational and memory costs scale at least linearly with the hierarchy size, which limits their applicability to large-scale hierarchies because the structure encoder operates over the entire hierarchy.

\begin{figure*}[t]
  \centering
  \includegraphics[width=0.9\linewidth]{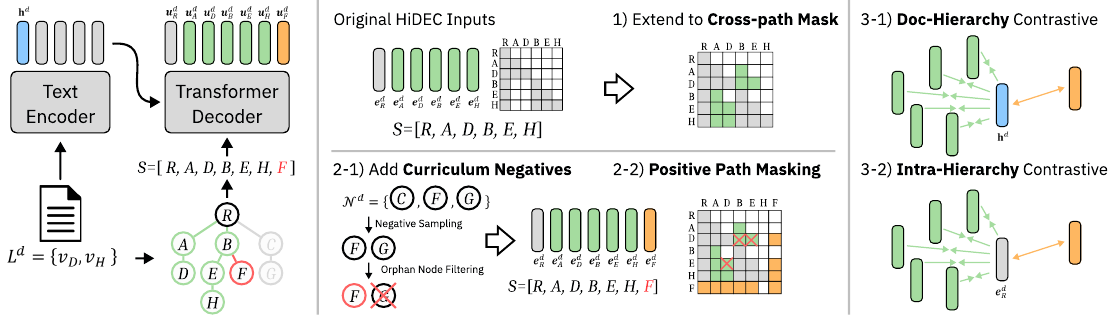}
  \caption{Overview of HiCroN. HiCroN redesigns attention, supervision, and objective within a sub-hierarchy generation framework. It replaces the ancestral mask with a cross-path mask for interactions across parallel paths, augments gold sub-hierarchies with root-reachable negative paths and partially observed positive paths through curriculum negative sampling and positive path masking, and uses the introduced negatives to enable dual-space structural contrastive learning over the document-hierarchy and intra-hierarchy spaces.}
  \label{fig:2}
\end{figure*}

\subsection{Sequence-generation Approaches} To reduce the dependency on the hierarchy size, recent methods \cite{SG-HBM,SG-HiDEC,SG-HiGen,SG-Seq2Tree,SG-PAAM-HiA-T5, SG-RADAr} reformulate HTC as a sequence generation problem. Among them, HiDEC \cite{SG-HiDEC} is a representative sub-hierarchy generation approach that linearizes document-specific sub-hierarchies into target label sequences and uses an ancestral attention mask to restrict each label to its root-to-label path. This design improves training and inference scalability by operating on document-specific sub-hierarchies rather than the full label space. HBM \cite{SG-HBM} extends HiDEC with a decoupled pairwise ranking objective \cite{Obj-ZLPR} and learnable per-unit bounds to address label imbalance. However, existing sub-hierarchy generation methods still rely on ancestor-only attention and positive-only supervision, which limit cross-path interaction and negative supervision. Moreover, prior sequence-generation methods primarily use encoder-decoder architectures, leaving decoder-only LLM backbones underexplored. 

\subsection{Contrastive Learning in HTC} Contrastive learning \cite{Obj-InfoNCE,Obj-SupCon} has been shown to improve label-aware representations in HTC. HGCLR \cite{DE-HGCLR} incorporates hierarchical structure into the text encoder through hierarchy-guided contrastive learning. HyILR \cite{DE-HyILR} selects structurally relevant negatives using distances in hyperbolic space. These methods, however, are built on the dual-encoder paradigm, and whether contrastive learning can be applied to sub-hierarchy generation approaches, which use only the gold sub-hierarchy, remains unexplored.

\section{Preliminaries}
\label{sec:3}

\subsection{Problem Formulation} Following HiDEC \cite{SG-HiDEC}, we formulate HTC as a sub-hierarchy sequence generation task. The hierarchy is represented as a tree or directed acyclic graph $\mathcal{G} = (\mathcal{V}, \vec{\mathcal{E}})$, where $\mathcal{V} = \{v_1, \dots, v_C\}$ is the set of $C$ labels and $\vec{\mathcal{E}} = \{(v_i, v_j) \mid v_j \in \mathrm{child}(v_i)\}$ is the set of parent-to-child edges. Each document $d$ is associated with a label set $L^d \subseteq \mathcal{V}$, and its document-specific sub-hierarchy $\mathcal{G}^d = (\mathcal{V}^d, \vec{\mathcal{E}}^d)$ is constructed from $L^d$ together with all of its ancestors. $\mathcal{G}^d$ is linearized into a sequence $\mathbf{S}$ using depth-first search, with \texttt{[END]} marking the end of each path.\footnote{Following HBM \cite{SG-HBM}, we omit the path-delimiter tokens \texttt{(} and \texttt{)} originally used in HiDEC, which preserves performance while significantly shortening the sub-hierarchy sequence.}

\subsection{Design Constraints in HiDEC} HiDEC's design imposes three constraints that motivate HiCroN.

\noindent \textbf{a) \textit{Ancestral mask.}} HiDEC applies an ancestral mask $\mathbf{M}$ to the self-attention over $\mathbf{S}$:
\begin{equation}
\mathbf{M}_{ij} = 
\begin{cases} 
0 & \text{if } v_j \in \mathrm{ancestor}(v_i) \cup \{v_i\} \\ 
-\infty & \text{otherwise.}
\end{cases}
\label{eq:1}
\end{equation}
Under this mask, each label attends only to ancestor labels and itself on its own root-to-label path, blocking interaction across parallel paths.

\noindent \textbf{b) \textit{Positive-only supervision.}} HiDEC is trained only on the gold sub-hierarchy $\mathcal{G}^d$. Therefore, the model is never exposed to negative labels during training and receives no direct supervision for distinguishing structurally plausible but incorrect labels.

\noindent \textbf{c) \textit{Classification-only objective.}} With no negative labels available, the objective remains classification-only, preventing the model from exploiting contrastive learning.

\section{HiCroN}
\label{sec:4}

Motivated by the observation that HiDEC’s ancestor-only design jointly restricts attention, supervision and objective, as depicted in Figure ~\ref{fig:2}, we propose HiCroN, a hierarchy decoder that redesigns attention, supervision, and objective within a sub-hierarchy generation framework. 

\subsection{Cross-path Mask}
\label{sec:4.1}

The ancestral mask blocks interaction across parallel paths, making it particularly restrictive for multi-path documents. To address this limitation, we replace it with a cross-path mask that allows each label to attend to labels at or above its own hierarchical depth within the sub-hierarchy.

This relaxation, however, introduces a structural ambiguity. Under the ancestral mask, each query attends only to labels on its ancestor path, where relative depth uniquely determines tree distance. In contrast, under the cross-path mask, labels at the same depth may lie on different paths and have different tree distances. To encode this distinction, we add a learnable scalar bias indexed by tree distance, following the spatial encoding of Graphormer~\citep{Model-Graphormer}.

Let $\mathrm{depth}(v)$ denote the depth of a label $v$, with $\mathrm{depth}(v_{\mathrm{root}}) = 0$, and $b_{\mathrm{dist}(v_i, v_j)}$ denote the learnable tree distance bias between $v_i$ and $v_j$. For query $v_i$ and key $v_j$, we define the cross-path mask $\mathbf{M}^{\mathrm{cp}}$ as
\begin{equation}
    \mathbf{M}^{\mathrm{cp}}_{ij} =
    \begin{cases}
        b_{\mathrm{dist}(v_i, v_j)} & \text{if } \mathrm{depth}(v_j) \leq \mathrm{depth}(v_i), \\
        -\infty & \text{otherwise}.
    \end{cases}
    \label{eq:2}
\end{equation}
This enables cross-path information flow that is excluded by the ancestral mask.

\subsection{Curriculum Negative Sampling with Positive Path Masking}
\label{sec:4.2}

The cross-path mask $\mathbf{M}^{\mathrm{cp}}$ introduces a train-inference discrepancy. During training, $\mathbf{M}^{\mathrm{cp}}$ is applied to the gold sub-hierarchy $\mathcal{G}^d$, whereas during inference, the predicted sub-hierarchy $\hat{\mathcal{G}}^d_p$ is constructed incrementally. Consequently, $\hat{\mathcal{G}}^d_p$ may include erroneous negative paths and omit parts of the true positive paths. We address two failure modes based on curriculum negative sampling with positive path masking.

\subsubsection{Curriculum Negative Sampling} 
To expose the model to negative paths during training, we augment the gold sub-hierarchy $\mathcal{G}^d$ with labels sampled from a document-specific negative pool. For a document $d$, we define the negative pool as $\mathcal{N}^d = \mathcal{V} \setminus \mathcal{V}^d$, the set of labels that are neither positive nor ancestors of any positive label. At epoch $t$, we uniformly sample $n_t = \lfloor \alpha_t \cdot |\mathcal{N}^d| \rfloor$ labels from $\mathcal{N}^d$ with a negative sampling ratio $\alpha_t$, and add them to $\mathcal{G}^d$ to form an augmented sub-hierarchy $\widetilde{\mathcal{G}}^d_t$. To ensure that every sampled label is root-reachable within $\widetilde{\mathcal{G}}^d_t$, we filter orphan nodes using a top-down consistency check in breadth-first search order, retaining only sampled labels whose parent is the root, a positive label, or a previously retained sampled label.

The number of sampled negatives controls training difficulty: a larger $n_t$ yields a denser augmented sub-hierarchy and forces the model to distinguish gold paths from a larger set of structurally plausible negatives. Because this difficulty should evolve with the model over time, we vary $\alpha_t$ across epochs using a piecewise linear schedule with non-peak endpoints fixed at zero, parameterized by a peak value $\alpha$ and a trajectory type. We consider four schedule types: warmup ($0 \to \alpha$), decay ($\alpha \to 0$), warmup-decay ($0 \to \alpha \to 0$), and decay-warmup ($\alpha \to 0 \to \alpha$).

\begin{table}[t]
\centering
\resizebox{\columnwidth}{!}{%
\begin{tabular}{lcccrcccc}
\toprule
\multicolumn{1}{c}{Dataset} & Labels & Depth & Avg & \multicolumn{1}{c}{$|\textbf{S}|$} & M-path (\%) & Train & Val & Test \\
\midrule
RCV1-v2   & 103   & 4 & 3.24 & 4.18 & 31.17 & 20,833 & 2,316  & 781,265 \\
NYT       & 166   & 8 & 7.60 & 8.61 & 62.90 & 23,345 & 5,834  & 7,292   \\
EURLEX57K & 4,271 & 5 & 5.00 & 14.43& 99.43 & 45,000 & 6,000  & 6,000   \\
\bottomrule
\end{tabular}%
}
\caption{Dataset statistics. Labels, Depth, and Avg denote the total number of labels, the maximum depth of the label hierarchy and the average number of labels per document, respectively. $|\textbf{S}|$ denotes the average length of positive-only sub-hierarchy sequence on the training dataset, and M-path (\%) denotes the proportion of documents annotated with multi-path sub-hierarchies.}
\label{tab:1}
\end{table}

\subsubsection{Positive Path Masking}
While curriculum negative sampling addresses erroneous path inclusion at inference, the predicted sub-hierarchy may also omit parts of the true positive paths. To this end, we introduce positive path masking, a stochastic perturbation of the cross-path mask applied only to multi-path documents.

For a query $v_i$, let $\mathcal{O}_i$ denote the set of positive labels that are neither on $v_i$'s ancestral path nor $v_i$ itself nor its descendants on the same path. We construct a stochastic dropout set $\mathcal{D}_i \subseteq \mathcal{O}_i$ by independently sampling each label in $\mathcal{O}_i$ with probability $p_{\mathrm{mask}}$. When a node is sampled, its descendants within $\mathcal{O}_i$ are also added to $\mathcal{D}_i$. This cascading reflects that an erroneously dropped node at inference typically removes its entire downstream sub-path rather than creating an isolated gap.

We then perturb the cross-path mask by additionally blocking the attention from $v_i$ to nodes in $\mathcal{D}_i$:
\begin{equation}
\widetilde{\mathbf{M}}^{\mathrm{cp}}_{ij} =
\begin{cases}
-\infty & \text{if } v_j \in \mathcal{D}_i \\
\mathbf{M}^{\mathrm{cp}}_{ij} & \text{otherwise.}
\end{cases}
\label{eq:3}
\end{equation}
Training with $\widetilde{\mathbf{M}}^{\mathrm{cp}}$ exposes the model to contexts in which other positive paths are missing or incomplete. This improves robustness to inference-time path omissions.

\subsection{Dual-space Structural Contrastive Learning}
\label{sec:4.3}

Curriculum negative sampling introduces root-reachable negatives into the document-specific augmented sub-hierarchy $\widetilde{\mathcal{G}}^d$, enabling contrastive learning within scalable sub-hierarchy generation. Unlike prior contrastive HTC methods relying on batch-level negatives, we draw our negatives from the same document-specific augmented sub-hierarchy. These negatives preserve root reachability and ground the contrastive signal in the hierarchy itself. We exploit this signal through two complementary alignments: a document-hierarchy alignment between the document and its associated initial label representations, and an intra-hierarchy alignment over the contextualized representations within $\widetilde{\mathcal{G}}^d$. We refer to the resulting objective as a dual-space structural contrastive objective.

\subsubsection{Contrastive Objective}
Both alignments share the same contrastive formulation. For a document $d$ with at least one negative, we define the positive set $\mathcal{P} = \mathcal{V}^d \setminus \{v_{\mathrm{root}}\}$ and the negative set $\mathcal{N} = \widetilde{\mathcal{V}}^d \setminus \mathcal{V}^d$. Given an anchor embedding $a$ and a label embedding function $\phi$, we define the supervised contrastive objective \cite{Obj-SupCon} as:
\begin{equation}
\mathcal{L}_{\mathrm{SupCon}}(a, \phi) = -\frac{1}{|\mathcal{P}|} \sum_{v \in \mathcal{P}} \log \frac{e^{s(a, v) / \tau}}{\sum_{u \in \mathcal{P} \cup \mathcal{N}} e^{s(a, u) / \tau}},
\label{eq:4}
\end{equation}
where $s(a, x) = \cos(g_a(a), g_\phi(\phi(x)))$, $g_a$ and $g_\phi$ are projection MLPs, $\cos(\cdot, \cdot)$ denotes cosine similarity, and $\tau$ is a temperature parameter. The two alignments instantiate this objective with different $a$, $\phi$, and projection configuration $(g_a, g_\phi)$.

\subsubsection{Document-hierarchy Alignment} This alignment instantiates the contrastive objective using the document representation as the anchor and the pre-decoder label representations, the initial label embeddings before any decoder processing, as the keys. Let $h^d \in \mathbb{R}^{d_h}$ denote the document representation produced by the text encoder, i.e., the representation of the \texttt{[CLS]} token for encoder-decoder backbones and of the \texttt{[EOS]} token for decoder-only LLM backbones. Let $e_v \in \mathbb{R}^{d_e}$ denote the initial representation of label $v$ in $\widetilde{\mathcal{G}}^d$, which serves as the decoder's input for $v$. We set $a = h^d$ and $\phi(v) = e_v$. Because $h^d$ and $e_v$ reside in different representation spaces, we use two separate projection MLPs, $g_a = f_h : \mathbb{R}^{d_h} \to \mathbb{R}^{d_p}$ and $g_\phi = f_e : \mathbb{R}^{d_e} \to \mathbb{R}^{d_p}$. We denote the resulting objective as $\mathcal{L}_{\mathrm{doc}}$.

\subsubsection{Intra-hierarchy Alignment} This alignment instantiates the contrastive objective using the decoder outputs, the hidden representation of the root $v_{\mathrm{root}}$, as the anchor and the others as the keys. Let $u_v \in \mathbb{R}^{d_u}$ denote the decoder hidden state of node $v$. We set $a = u_{\mathrm{root}}$ and $\phi(v) = u_v$. The root hidden state serves as a document-conditioned anchor for sub-hierarchy generation. We use a shared projection MLP, $g_a = g_\phi = f_u : \mathbb{R}^{d_u} \to \mathbb{R}^{d_p}$, as the anchor and keys lie in the same decoder hidden space. We denote the resulting objective as $\mathcal{L}_{\mathrm{intra}}$.

\subsubsection{Total Objective}
We combine the base classification objective with the dual-space structural contrastive objective:
\begin{equation}
\mathcal{L}_{\mathrm{total}} = \mathcal{L}_{\mathrm{base}} + \lambda_{\mathrm{doc}} \mathcal{L}_{\mathrm{doc}} + \lambda_{\mathrm{intra}} \mathcal{L}_{\mathrm{intra}},
\label{eq:5}
\end{equation}
where $\lambda_{\mathrm{doc}}$ and $\lambda_{\mathrm{intra}}$ are objective weights. All terms are computed on the same augmented sub-hierarchy, which provides a consistent supervision space for both classification and contrastive learning.

\begin{table*}[t]
\centering
\resizebox{0.9\textwidth}{!}{%
\begin{tabular}{lccllllll}
\toprule
\multicolumn{1}{c}{\raisebox{-1.5ex}[0pt][0pt]{Model}}
  & \raisebox{-1.5ex}[0pt][0pt]{LM}
  & \multicolumn{1}{c}{\raisebox{-1.5ex}[0pt][0pt]{Obj}}
  & \multicolumn{2}{c}{NYT}
  & \multicolumn{2}{c}{EURLEX57K}
  & \multicolumn{2}{c}{RCV1-v2} \\
\cmidrule(lr){4-5}\cmidrule(lr){6-7}\cmidrule(lr){8-9}
  & & & MicroF1 & MacroF1 & MicroF1 & MacroF1 & MicroF1 & MacroF1 \\
\midrule

\quad BERT \cite{DE-HiAGM}         & BERT    & BCE    & 78.24 & 66.08 & -     & -     & 85.65 & 67.02 \\
\rowcolor{gray!20}
\multicolumn{9}{l}{\textbf{Dual-encoder}} \\
\quad HiAGM \cite{DE-HiAGM}        & BERT    & BCE    & 78.64 & 66.76 & -     & -     & 85.58 & 67.93 \\
\quad HTCInfoMax \cite{DE-HTCInfoMax}   & BERT    & BCE    & 78.75 & 67.31 & -     & -     & 85.53 & 67.09 \\
\quad HiMatch \cite{DE-HiMatch}      & BERT    & BCE    & 76.79 & 63.89 & -     & -     & 86.33 & 68.66 \\
\quad HGCLR \cite{DE-HGCLR}        & BERT    & BCE    & 78.86 & 67.96 & -     & -     & 86.49 & 68.31 \\
\quad HBGL \cite{DE-HBGL}          & BERT    & BCE   & 80.47 & 70.19 & - & - & 87.23 & 71.07 \\
\quad HPT \cite{DE-HPT}          & BERT    & ZLPR   & 80.42 & 70.42 & - & - & 87.26 & 69.53 \\
\quad HPT \cite{SG-HBM}          & BERT    & HBM    & 80.42 & 70.23 & 75.78 & \underline{28.70} & 87.82 & 70.55 \\
\quad HiTIN \cite{DE-HiTIN}        & BERT    & BCE    & 79.65 & 69.31 & -     & -     & 86.71 & 69.95 \\
\quad HJCL \cite{DE-HJCL}        & BERT    & ZLPR    & 80.52 & 70.02 & -     & -     & 87.04 & 70.49 \\
\quad HILL \cite{DE-HILL}         & BERT    & BCE    & 80.47 & 69.96 & -     & -     & 87.31 & 70.12 \\
\quad HALB \cite{DE-HALB}         & BERT    & Focal    & 79.56 & 69.28 & -     & -     & 86.94 & 69.32 \\
\quad HiSR \cite{DE-HiSR}         & BERT    & BCE    & 80.32 & 70.11 & -     & -     & 87.59 & 70.72 \\
\quad HyILR \cite{DE-HyILR}        & BERT    & BCE    & \textbf{81.26} & \underline{70.71} & -     & -     & 87.41 & 71.20 \\
\quad HYDRA-Global \cite{DE-hydra}        & RoBERTa    & BCE    & 81.91 & 72.74 & 75.74     & 27.93     & 87.67 & 70.58 \\
\quad HYDRA-Nested \cite{DE-hydra}        & RoBERTa    & BCE    & 81.87 & 72.43 & 75.84     & 27.65     & 87.73 & 71.12 \\

\rowcolor{gray!20}\multicolumn{9}{l}{\textbf{Sequence generation}} \\
\quad Seq2Tree \cite{SG-Seq2Tree}     & T5      & BCE    & -     & -     & -     & -     & 86.88 & 70.01 \\
\quad PAAM-HiA-T5 \cite{SG-PAAM-HiA-T5} & T5 & BCE & 77.52 & 65.97 & - & - & 87.22 & 70.02 \\
\quad RADAr \cite{SG-RADAr}         & RoBERTa    & ASL    & 79.84 & 68.64 & -     & -     & 87.23 & 69.64 \\
\quad HiDEC \cite{SG-HiDEC}        & BERT    & BCE    & 79.99 & 69.64 & 75.14 & 27.91 & 87.96 & 69.97 \\
\quad HiDEC \cite{SG-HBM}        & BERT    & HBM    & 80.52 & 70.69 & \textbf{76.48} & \textbf{28.77} & 87.81 & \underline{71.47} \\

\rowcolor{gray!20}\multicolumn{9}{l}{\textbf{Our Implementations}} \\
\quad HiDEC   & BERT  & BCE & 80.29$_{\phantom{+0.00}}$ & 70.17$_{\phantom{+0.00}}$ & 74.52$_{\phantom{+0.00}}$ & 27.17$_{\phantom{+0.00}}$ & 87.85$_{\phantom{+0.00}}$ & 70.91$_{\phantom{+0.00}}$ \\
\quad HiCroN  & BERT  & BCE & 80.50$^{**}_{\color{red}+0.21}$ & 70.29$_{\color{red}+0.12}$ & 74.39$_{-0.13}$ & 26.25$_{-0.92}$ & \textbf{88.07}$^{**}_{\color{red}+0.22}$ & 71.34$^{**}_{\color{red}+0.43}$ \\
\midrule

\quad HiDEC   & BERT  & HBM & 80.31$_{\phantom{+0.00}}$ & 70.30$_{\phantom{+0.00}}$ & 75.70$_{\phantom{+0.00}}$ & 27.76$_{\phantom{+0.00}}$ & 87.65$_{\phantom{+0.00}}$ & 70.91$_{\phantom{+0.00}}$ \\
\quad HiCroN  & BERT  & HBM & \underline{80.83}$^{**}_{\color{red}+0.52}$ & \textbf{70.92}$^{**}_{\color{red}+0.62}$ & \underline{76.14}$^{**}_{\color{red}+0.44}$ & 28.03$^{*}_{\color{red}+0.27}$ & \underline{87.99}$^{**}_{\color{red}+0.34}$ & \textbf{71.70}$^{**}_{\color{red}+0.79}$ \\
\midrule

\quad HiDEC   & RoBERTa  & HBM & 81.96$_{\phantom{+0.00}}$ & 73.30$_{\phantom{+0.00}}$ & 75.75$_{\phantom{+0.00}}$ & 27.84$_{\phantom{+0.00}}$ & 88.26$_{\phantom{+0.00}}$ & 72.33$_{\phantom{+0.00}}$ \\
\quad HiCroN  & RoBERTa  & HBM & 82.26$^{**}_{\color{red}+0.30}$ & 73.87$^{**}_{\color{red}+0.57}$ & 75.91$^{**}_{\color{red}+0.16}$ & 27.78$_{-0.06}$ & 88.56$^{**}_{\color{red}+0.30}$ & 73.06$^{**}_{\color{red}+0.73}$ \\
\midrule

\quad HiDEC   & LLaMA & HBM & 82.57$_{\phantom{+0.00}}$ & 74.29$_{\phantom{+0.00}}$ & 77.34$_{\phantom{+0.00}}$ & 29.22$_{\phantom{+0.00}}$ & 88.68$_{\phantom{+0.00}}$ & 72.61$_{\phantom{+0.00}}$ \\
\quad HiCroN  & LLaMA & HBM & 82.82$^{**}_{\color{red}+0.25}$ & 74.48$_{\color{red}+0.19}$ & 77.60$^{**}_{\color{red}+0.26}$ & 28.96$_{-0.26}$ & 89.00$^{**}_{\color{red}+0.32}$ & 73.39$^{**}_{\color{red}+0.78}$ \\
\bottomrule
\end{tabular}%
}

\caption{Standard F1 results on three HTC benchmarks. We report Micro-F1 and Macro-F1 (\%). LM denotes the backbone language model, and Obj denotes the base objective. Bold and underline indicate the best and second-best scores in each column among BERT-based models, excluding RoBERTa- and LLaMA-based rows. Subscripts report the performance difference of HiCroN relative to HiDEC under the same LM and Obj setting, with positive values highlighted in red. Dashes (-) denote scores not reported in the original work. $^{*}$ and $^{**}$ denote one-sided Mann-Whitney $U$ significance at $p<0.05$ and $p<0.01$, respectively. HYDRA results on EURLEX57K are our implementation based on the  original source code and settings.}
\label{tab:2}
\end{table*}
\begin{table}[t]
\centering
\resizebox{0.70\columnwidth}{!}{%
\begin{tabular}{lcccc}
\toprule
\multicolumn{1}{c}{\raisebox{-1.5ex}[0pt][0pt]{Model}}
  & \multicolumn{2}{c}{NYT}
  & \multicolumn{2}{c}{RCV1-v2} \\
\cmidrule(lr){2-3}\cmidrule(lr){4-5}
  & Hi-MiF1 & Hi-MaF1 & Hi-MiF1 & Hi-MaF1 \\
\midrule
HGCLR               & 78.04 & 66.27 & 85.94 & 67.51 \\
HILL                & 78.64 & 67.34 & 86.46 & 68.54 \\
HiSR                & 79.14 & 68.16 & 87.12 & 69.81 \\
HyILR               & \underline{80.55} & 69.06 & 87.13 & 70.18 \\
HiDEC               & 80.31 & \underline{70.30}  & \underline{87.65} & \underline{70.91} \\
HiCroN              & \textbf{80.83} & \textbf{70.92}  & \textbf{87.99} & \textbf{71.70} \\
\bottomrule
\end{tabular}%
}
\caption{Hierarchy-aware F1 results on NYT and RCV1-v2 with BERT backbones. We report Hi-Micro-F1 and Hi-Macro-F1 (\%). Bold and underline indicate the best and second-best scores in each column, respectively.}
\label{tab:3}
\end{table}

\section{Experiments}
\label{sec:5}

\subsection{Experimental Setup}
\label{sec:5.1}

\subsubsection{Datasets and Evaluation Metrics}
We evaluate HiCroN on three standard HTC benchmarks: RCV1-v2 \citep{Data-RCV1v2}, NYT \citep{Data-NYT}, and EURLEX57K \citep{Data-EURLEX57K}. Dataset statistics are summarized in Table~\ref{tab:1}. These benchmarks cover diverse hierarchy scales, ranging from 103 to 4{,}271 labels, and include 31.17\% to 99.43\% multi-path documents. EURLEX57K is particularly useful for evaluating cross-path modeling because it has the largest hierarchy and the highest proportion of multi-path documents. Following prior work \citep{DE-HiAGM,SG-HBM}, we adopt the same data preprocessing for fair comparison.

We report standard Micro-F1 and Macro-F1, along with their hierarchy-aware variants Hi-Micro-F1 and Hi-Macro-F1 \citep{SG-Seq2Tree}. The hierarchy-aware metrics count a predicted label as correct only if all of its ancestors are also predicted.
Both metric families serve complementary purposes: standard F1 enables comparison with prior HTC methods, while hierarchy-aware F1 provides a strict assessment of hierarchical consistency. For parent-to-child classification models such as HiDEC and HiCroN, hierarchy-aware F1 scores coincide with the standard ones because their predictions are path-complete by construction. For other classification baselines, the standard metrics may credit path-incomplete predictions that the hierarchy-aware variants correctly penalize.

\subsubsection{Implementation Details}
We instantiate HiCroN under both encoder-decoder and decoder-only settings. In the encoder-decoder setting, we use BERT-base
\citep{Model-BERT} and RoBERTa
\citep{RoBERTa} with a 2-layer Transformer decoder, following HiDEC \citep{SG-HiDEC}. In the decoder-only setting, we use LLaMA-3.2-1B
\citep{Model-llama} fine-tuned with LoRA \citep{Lora}. The projection MLPs $f_h$, $f_e$, and $f_u$ are 2-layer ReLU networks that map into a shared space, with $d_p = 768$ for the encoder-decoder setting and $d_p = 256$ for the decoder-only setting. The HiCroN-specific hyperparameters are set to $p_{\mathrm{mask}} = 0.1$, $\tau = 0.07$, and $\lambda_{\mathrm{doc}} = \lambda_{\mathrm{intra}} = 0.1$ for the encoder-decoder setting, whereas $\lambda_{\mathrm{doc}} = \lambda_{\mathrm{intra}} = 0.01$ for the decoder-only setting. For the curriculum schedule, the peak value $\alpha$ is set per dataset so that the average number of negatives sampled at the peak approximately matches the mean sub-hierarchy sequence length $|S|$ on the training set, and the schedule is chosen per dataset and backbone based on validation performance. The resulting configurations $(\alpha, \mathrm{schedule})$ are $(0.2, \mathrm{decay\text{-}warmup})$ for NYT and $(0.02, \mathrm{warmup\text{-}decay})$ for EURLEX57K under all backbones, while RCV1-v2 uses $(0.15, \mathrm{warmup})$ under the encoder-decoder setting and $(0.15, \mathrm{warmup\text{-}decay})$ under the decoder-only setting. We adopt BCE or HBM \citep{SG-HBM} as the base classification objective $\mathcal{L}_{\mathrm{base}}$. We report averages over 10 random seeds for BERT- and RoBERTa-based experiments and 5 random seeds for LLaMA-based experiments. For the analysis experiments, we use 5 random seeds. Additional details are provided in the extended version.

\subsubsection{Comparison Models}
We compare HiCroN with prior HTC methods from two paradigms.
First, the dual-encoder-based methods include HiAGM \citep{DE-HiAGM}, HiMatch \citep{DE-HiMatch}, HTCInfoMax \citep{DE-HTCInfoMax}, HGCLR \citep{DE-HGCLR}, HPT \citep{DE-HPT}, HBGL \citep{DE-HBGL}, HJCL \citep{DE-HJCL}, HiTIN \citep{DE-HiTIN}, HALB \citep{DE-HALB}, HILL \citep{DE-HILL}, HiSR \citep{DE-HiSR}, HyILR \citep{DE-HyILR}, and HYDRA \citep{DE-hydra}. Second, the sequence-generation-based methods include Seq2Tree \citep{SG-Seq2Tree}, PAAM-HiA-T5 \citep{SG-PAAM-HiA-T5}, RADAr \citep{SG-RADAr}, HiDEC \citep{SG-HiDEC}, and HBM \citep{SG-HBM}.

\subsection{Results}
\label{sec:5.2}

Table~\ref{tab:2} reports the standard F1 results on three HTC benchmarks. In the BERT-based setting, HiCroN shows a generally favorable trend over HiDEC, although the consistency of this gain depends on the base objective. Under BCE, HiCroN improves both Micro-F1 and Macro-F1 on NYT and RCV1-v2, with EURLEX57K as the exception. Under HBM, however, HiCroN consistently outperforms HiDEC across all three benchmarks and both F1 metrics. These results indicate the HBM is a more reliable base objective for HiCroN; we use HBM in subsequent experiments.

The exception on EURLEX57K under BCE is likely related to its severe target/non-target imbalance induced by the large hierarchy \cite{SG-HBM} and amplified by HiCroN's added negatives. In this setting, BCE can over-accumulate contributions from non-target child labels, whereas HBM mitigates this issue by emphasizing harder non-targets through its pairwise log-sum-exp formulation.

We next compare HiCroN with HBM against the full set of comparison models. HiCroN achieves the best Macro-F1 on NYT and RCV1-v2 and the second-best Micro-F1 across all three benchmarks. Two cases are worth noting. First, HyILR reports a higher Micro-F1 on NYT, but this advantage does not hold under the hierarchy-aware evaluation reported in Table~\ref{tab:3}. Second, on EURLEX57K, the original paper reports higher scores for HiDEC with HBM than our shared-protocol run based on the official HBM codebase. Nevertheless, under the same shared protocol, HiCroN with HBM consistently outperforms HiDEC with HBM across all three benchmarks. Under RoBERTa, HiCroN outperforms both its matched HiDEC counterpart and HYDRA on five of six metrics. This consistent tendency indicates that HiCroN’s benefits are not specific to the BERT backbone. Overall, these results show that HiCroN with HBM is highly competitive and often achieves the strongest performance.

Table~\ref{tab:3} evaluates whether HiCroN’s standard F1 gains remain hierarchy-consistent.
Under hierarchy-aware F1, which requires predicted labels to be path-complete, HiCroN achieves the best Hi-Micro-F1 and Hi-Macro-F1 on both NYT and RCV1-v2. Thus, HiCroN’s gains persist even under a strict evaluation criterion that penalizes hierarchy-inconsistent predictions.

In Table~\ref{tab:2}, we further evaluate HiCroN with a decoder-only LLM backbone, a setting that has not been explored in prior sequence-generation HTC work. The decoder-only results show the same overall tendency observed under BERT: HiCroN outperforms its matched HiDEC counterpart, with EURLEX57K Macro-F1 as the sole exception. This consistent pattern indicates that HiCroN’s benefits are not tied to the encoder–decoder architecture.

\subsection{Analysis}
\label{sec:5.3}

\begin{table}[t]
\centering
\resizebox{0.85\columnwidth}{!}{%
\begin{tabular}{lcccc}
\toprule
\multicolumn{1}{c}{\raisebox{-1.5ex}[0pt][0pt]{Variant}}
  & \multicolumn{2}{c}{NYT}
  & \multicolumn{2}{c}{EURLEX57K} \\
\cmidrule(lr){2-3}\cmidrule(lr){4-5}
  & MiF1 & MaF1 & MiF1 & MaF1 \\
\midrule
HiDEC (baseline)
  & 80.39 & 70.46 & 75.65 & 27.58 \\
 $+$ Cross-path mask
  & 80.22 & 70.25 & 75.63 & 27.78 \\
 $+$ Curriculum NS w/ PPM
  & 80.64 & 70.65 & 76.00 & 27.93 \\
\quad $-$ Curriculum NS
  & 80.66 & 70.65 & 75.66 & 27.80 \\
\quad $-$ PPM
  & 80.77 & 70.78 & 75.87 & 27.87 \\
 $+$ Dual-space CL (\textbf{HiCroN})
  & \textbf{80.84} & \textbf{70.83} & \textbf{76.11} & \textbf{28.03} \\
\quad $-$ Doc-Hier CL
  & 80.71 & 70.80 & 76.03 & 27.82 \\
\quad $-$ Intra-Hier CL
  & 80.69 & 70.70 & 76.01 & 27.70 \\
\quad $-$ PPM
  & 80.75 & 70.83 & 76.01 & 27.92 \\
\midrule
\textit{del.} Distance bias
  & 80.64 & 70.71 & 76.00 & 27.83 \\
\textit{r.p.} Ancestor mask
  & 80.65 & 70.64 & 75.98 & 28.04 \\
\bottomrule
\addlinespace[2pt]
\multicolumn{5}{@{}c@{}}{\footnotesize NS: Negative Sampling / PPM: Positive Path Masking / CL: Contrastive Learning}\\
\end{tabular}%
}
\caption{Component analysis on NYT and EURLEX57K. ``$+$'' rows indicate cumulative component additions, while ``$-$'' rows indicate leave-one-out ablations from the corresponding cumulative step. \textit{del.} (deletion) and \textit{r.p.} (replacement) rows are variants of the full HiCroN model.}
\label{tab:4}
\end{table}

\subsubsection{Component Analysis} We conduct a component analysis on NYT and EURLEX57K, as reported in Table~\ref{tab:4}. The cross-path mask alone has a limited effect, consistent with the train-inference discrepancy: relaxing the ancestral mask is insufficient without additional supervision. Adding curriculum negative sampling with positive path masking improves both Micro-F1 and Macro-F1. Within this step, removing curriculum negative sampling causes a large Micro-F1 drop on EURLEX57K, indicating that training difficulty control is particularly important for datasets with large hierarchy. By design, positive path masking is applied only to multi-path documents because single-path documents contain no alternative positive path to mask. Removing PPM yields only small, sign-inconsistent changes on NYT across ablation stages, but consistently degrades EURLEX57K on both metrics, indicating that PPM is reliably beneficial when multi-path structure is sufficiently abundant. The dual-space structural contrastive objective yields further gains. Removing either alignment degrades performance, with the largest impact observed on EURLEX57K Macro-F1. This supports the complementarity of the two alignments, while the intra-hierarchy alignment contributes slightly more.

With curriculum negative sampling and dual-space contrastive learning retained, the ancestral variant improves over HiDEC but trails HiCroN on three of four metrics. Positive path masking has no additional effect under ancestral masking. This supports the complementary benefits of structure-aware cross-path attention. Removing the tree-distance bias degrades all four metrics.
\begin{table}[t]
\centering
\resizebox{0.7\columnwidth}{!}{%
\begin{tabular}{lcccc}
\toprule
\multicolumn{1}{c}{\raisebox{-1.5ex}[0pt][0pt]{$n_t$ ($\alpha_{\text{nyt}}$ / $\alpha_{\text{eurlex}}$)}}
  & \multicolumn{2}{c}{NYT}
  & \multicolumn{2}{c}{EURLEX57K} \\
\cmidrule(lr){2-3}\cmidrule(lr){4-5}
  & MiF1 & MaF1 & MiF1 & MaF1 \\
\midrule
$|\textbf{S}|\times0.0$ (0.00 / 0.00)
  & 80.38 & 70.20           & 75.87 & 27.98 \\
$|\textbf{S}|\times0.5$ (0.10 / 0.01)
  & 80.82 & \textbf{70.91}  & 76.03 & 27.98 \\
$|\textbf{S}|\times1.0$ (0.20 / 0.02)$^\dagger$
  & \textbf{80.84} & 70.83  & \textbf{76.11} & \textbf{28.03} \\
$|\textbf{S}|\times1.5$ (0.25 / 0.03)
  & 80.76 & 70.82           & 76.11 & 27.89 \\
\bottomrule
\end{tabular}%

}
\caption{Negative ratio sensitivity on NYT and EURLEX57K. † denotes selected settings for Table 2.}
\label{tab:5}
\end{table}

\subsubsection{Negative Ratio Sensitivity}
Table~\ref{tab:5} reports the effect of the peak negative sampling ratio $\alpha$ on NYT and EURLEX57K. For each dataset, we vary $\alpha$ so that the expected number of sampled negatives at the peak corresponds to multiples of the average sub-hierarchy length $|S|$. The $|S|$-matched setting yields the best overall performance on both datasets, and is therefore used as the default for NYT and EURLEX57K.

\begin{table}[t]
\centering
\resizebox{0.90\columnwidth}{!}{%
\begin{tabular}{lcccccccc}
\toprule
\multicolumn{1}{c}{\raisebox{-1.5ex}[0pt][0pt]{Model}}
  & \multicolumn{4}{c}{NYT}
  & \multicolumn{4}{c}{EURLEX57K} \\
\cmidrule(lr){2-5}\cmidrule(lr){6-9}
  & P & R & MiF1 & MaF1 & P & R & MiF1 & MaF1 \\
\midrule
No Curr     & 81.32 & 80.29 & \underline{80.80} & 70.80 & \textbf{81.77} & 70.56 & 75.75 & 26.86 \\
Warmup          & \textbf{81.68} & 79.86 & 80.76 & \underline{70.81} & \underline{81.21} & 71.65 & \textbf{76.13} & 27.40 \\
Decay        & 80.40 & \textbf{81.12} & 80.75 & 70.79 & 79.25 & \underline{73.03} & 76.01 & \textbf{28.14} \\
DeWa$^\dagger$  & \underline{81.43} & 80.28 & \textbf{80.84} & \textbf{70.83} & 80.69 & 71.81 & 75.99 & 27.47 \\
WaDe$^\ddagger$  & 80.57 & \underline{80.83} & 80.69 & 70.58 & 79.45 & \textbf{73.04} & \underline{76.11} & \underline{28.03} \\
\bottomrule
\addlinespace[2pt]
\multicolumn{9}{@{}r@{}}{DeWa:Decay-Warmup / WaDe:Warmup-Decay}
\end{tabular}%
}
\caption{Curriculum scheduling comparison on NYT and EURLEX57K. The best and second-best scores in each column are shown in bold and underlined, respectively. $\dagger$ and $\ddagger$ denote the settings selected for NYT and EURLEX57K in Table \ref{tab:2}, respectively.}
\label{tab:6}
\end{table}

\subsubsection{Curriculum Scheduling}
Table \ref{tab:6} compares four piecewise-linear schedules, Warmup, Decay, DeWa, and WaDe, against No Curr, which fixes the negative sampling ratio at $\alpha$ throughout training. DeWa and WaDe denote decay-warmup and warmup-decay, respectively. Curriculum scheduling yields modest gains on NYT, where the smaller hierarchy offers fewer candidate negatives, but substantial gains on EURLEX57K reflecting its larger negative pool. The schedules exhibit a precision–recall trade-off shaped by their endpoints: schedules ending at the peak ratio, Warmup and DeWa, favor precision, whereas schedules ending at zero, Decay and WaDe, favor recall. This shows that the final level of negative-sampling pressure affects how conservatively the model predicts labels. Based on this trade-off, we adopt DeWa for NYT and WaDe for EURLEX57K.

\subsubsection{Effect of Cross-path Mask}
To examine whether the cross-path mask contributes to predicting paths that HiDEC misses, we compare per-path attention statistics between paths correctly predicted by HiCroN but missed by HiDEC, denoted as Win $W$, and paths correctly predicted by both models, denoted as Tie $T$, as reported in Table \ref{tab:7}. For each gold path $p$, we measure its per-path attention mass $\mathrm{A}(p)$ to keys on other gold paths under a teacher-forced gold sub-hierarchy; $\mathrm{A}_{W}$ and $\mathrm{A}_{T}$ are the means of $\mathrm{A}(p)$ over $W$ and $T$, respectively. 

On NYT and EURLEX57K, $\mathrm{A}_{W}$  is significantly larger than $\mathrm{A}_{T}$ under a one-sided Mann-Whitney U test, whereas RCV1-v2 shows no significant difference. 
The gap $\Delta$ increases monotonically with the benchmark's multi-path ratio, from RCV1-v2 to EURLEX57K.
This pattern indicates that cross-path attention is most actively exploited when multi-path structure is abundant, precisely where HiDEC's ancestral mask is most restrictive.

\begin{table}[t]
\centering
\resizebox{0.9\columnwidth}{!}{%
\begin{tabular}{lcccccc}
\toprule
\multicolumn{1}{c}{\raisebox{-1.5ex}[0pt][0pt]{Dataset}}
  & \multicolumn{1}{c}{\raisebox{-1.5ex}[0pt][0pt]{M-path (\%)}}
  & \multicolumn{2}{c}{$W$}
  & \multicolumn{2}{c}{$T$}
  & \multicolumn{1}{c}{\raisebox{-1.5ex}[0pt][0pt]{$\Delta$}} \\
\cmidrule(lr){3-4}\cmidrule(lr){5-6}
  & & $|W|$ & $\text{A}_W$ & $|T|$ & $\text{A}_T$ & \\
\midrule
RCV1-v2    & 31.17 & 57   & 0.280 & 1{,}244 & 0.275 & +0.005\phantom{$^*$} \\
NYT        & 62.90 & 561  & 0.354 & 8{,}312 & 0.333 & +0.021$^*$ \\
EURLEX57K  & 99.43 & 380  & 0.465 & 7{,}330 & 0.362 & +0.103$^*$ \\
\bottomrule
\end{tabular}%
}
\caption{Effect of the cross-path mask on three HTC benchmarks. $W$: gold paths correctly predicted by HiCroN but missed by HiDEC; $T$: gold paths correctly predicted by both. $\mathrm{A}_W$ and $\mathrm{A}_T$ are the corresponding mean per-path attention masses to other gold paths, and $\Delta = \mathrm{A}_W - \mathrm{A}_T$. $^{*}$ denotes one-sided Mann-Whitney $U$ significance at $p<10^{-4}$.}
\label{tab:7}
\end{table}

\section{Conclusion}
We presented \textbf{HiCroN}, a scalable hierarchy decoder that relaxes the ancestor-only bottleneck in sub-hierarchy generation through a cross-path mask, curriculum negative sampling with positive path masking, and a dual-space structural contrastive objective. Across three HTC benchmarks and three backbone settings, HiCroN generally improves over HiDEC under the HBM objective, with cross-path attention proving most beneficial on multi-path datasets. These findings show that relaxing the ancestor-only constraint expands both the interaction space and the supervision space of scalable sub-hierarchy generation, enabling cross-path interaction, negative supervision, and structural contrastive learning without requiring a full-hierarchy encoder.

\section*{Acknowledgments}
This research was supported by the “Advanced GPU Utilization Support Program” funded by the Government of the Republic of Korea (Ministry of Science and ICT).

\bibliography{aaai2027}

\newpage

\section{Extended Related Work}
\label{appendix:A}

This section provides a more detailed overview of the Related Work section by summarizing the main technical ideas of representative approaches.

\subsection{Dual-Encoder HTC Methods}
\label{appendix:A.1}

\textbf{HiAGM} \cite{DE-HiAGM} employs a graph convolutional network over the label hierarchy, aggregating text features with label features through soft-attention. \textbf{HTCInfoMax} \cite{DE-HTCInfoMax} introduces mutual information maximization between text representations and label prior distributions to enhance representation learning. \textbf{HiMatch} \cite{DE-HiMatch} formulates HTC as a matching problem between text and label semantics, jointly learning text-label alignment in a shared representation space. \textbf{HPT} \cite{DE-HPT} reformulates HTC as a prompt-tuning task, leveraging masked language modeling to generate label predictions from soft prompts. \textbf{HiTIN} \cite{DE-HiTIN} applies tree isomorphism networks to capture hierarchical dependencies with reduced computational overhead compared to full GCN approaches. \textbf{HILL} \cite{DE-HILL} introduces an information-lossless contrastive objective that embeds hierarchical structure into the text encoder while preserving label-level information across hierarchy levels. \textbf{K-HTC} \cite{DE-KHTC} integrates external knowledge graphs with knowledge-aware contrastive learning, enriching label semantics beyond the given hierarchy. \textbf{HBGL} \cite{DE-HBGL} exploits both global and local label hierarchies, using BERT to generate hierarchy-aware label embeddings that guide document representation without an external structure encoder. \textbf{HALB} \cite{DE-HALB} jointly addresses hierarchy awareness and label imbalance, combining a hierarchy-aware representation with a focal-style balanced objective. \textbf{HiSR} \cite{DE-HiSR} introduces a negative sample generation method for contrastive learning, synthesizing hard negatives that respect the label hierarchy. \textbf{HYDRA} \cite{DE-hydra} adopts a multi-head encoder-only architecture that predicts labels at each hierarchy level through dedicated classification heads, avoiding a separate graph encoder.

\subsection{Sequence-Generation HTC Methods}
\label{appendix:A.2}

\textbf{Seq2Tree} \cite{SG-Seq2Tree} reformulates HTC as a constrained sequence-to-tree generation task, employing grammar-constrained decoding to ensure that generated label sequences correspond to valid tree structures in the hierarchy. The generative approach by \textbf{PAAM-HiA-T5} \cite{SG-PAAM-HiA-T5} frames HTC as conditional sequence generation, training a sequence-to-sequence model to produce hierarchical label paths from the input document. \textbf{HiDEC} \cite{SG-HiDEC} reformulates HTC as sub-hierarchy sequence generation: for each document, it extracts a compact sub-hierarchy containing only the positive labels and their ancestors, linearizes it into a target sequence via DFS traversal, and trains a Transformer decoder under a hierarchy-aware attention mask that restricts each label's context to its ancestral path. At inference, HiDEC performs recursive hierarchy decoding, incrementally expanding the sub-hierarchy from the root by classifying, at each step, which children of the current leaves belong to the document. This design makes the computational cost independent of the total label set size, enabling scalability to large hierarchies. \textbf{HiGen} \cite{SG-HiGen} adopts a BART-based encoder-decoder architecture with task-specific pretraining and a level-guided semantic loss, directly generating label sequences. We exclude HiGen from our comparison because its backbone is further pretrained on a superset of NYT, and it does not report results on RCV1-v2 or EURLEX57K. Building on HiDEC's framework, \textbf{HBM} \cite{SG-HBM} addresses label imbalance in hierarchical classification by extending the ZLPR \cite{Obj-ZLPR} loss, a decoupled pairwise ranking objective originally proposed for general multi-label classification, with learnable per-unit bounds. \textbf{RADAr} \cite{SG-RADAr} employs a Transformer-based autoregressive decoder that generates label sequences directly from the document, trained with an asymmetric loss and without relying on the full label hierarchy at encoding time.

\subsection{Contrastive Learning for HTC}
\label{appendix:A.3}

\textbf{InfoNCE} \cite{Obj-InfoNCE} provides the foundational unsupervised contrastive objective, maximizing mutual information between positive pairs against a set of negatives. \textbf{SupCon} \cite{Obj-SupCon} extends this to the supervised setting by treating same-class instances as positives, and \textbf{HiMulConE} \cite{Obj-HiMulConE} further incorporates hierarchical label structure to weight positives and negatives according to their hierarchical relationships. In HTC, \textbf{HGCLR} \cite{DE-HGCLR} pioneers hierarchy-guided contrastive learning by embedding hierarchical structure directly into the text encoder through graph-augmented contrastive objectives. \textbf{HJCL} \cite{DE-HJCL} refines this direction with hierarchy-aware label-enhanced supervision, constructing contrastive pairs that reflect label co-occurrence patterns. \textbf{HyILR} \cite{DE-HyILR} further advances hierarchy-aware negative sampling by embedding labels in hyperbolic space and selecting structurally relevant negatives based on hyperbolic distance.
\section{HiDEC's Training and Inference Procedures}
\label{appendix:B}

This section details the training and inference procedures of HiDEC (Im et al., 2023), which serves as the base framework for HiCroN. We first describe how document-specific sub-hierarchies are linearized into target sequences, and then review HiDEC’s training objective and recursive inference procedure. The notation follows the Preliminaries section.

\subsection{Sub-Hierarchy Linearization}
\label{appendix:B.1}

Given a document $d$ with a positive label set $L^d$, the document-specific sub-hierarchy $\mathcal{G}^d = (V^d, \vec{E}^d)$ contains all positive labels and their ancestors:
\begin{equation}
    V^d = L^d \cup \{\, v \mid v \in \mathrm{ancestor}(v_j),\ v_j \in L^d \,\},
    \label{eq:subhier-vertices}
\end{equation}
\begin{equation}
    \vec{E}^d = \{\, (v_i, v_j) \mid v_j \in V^d,\ v_i = \mathrm{parent}(v_j) \,\}.
    \label{eq:subhier-edges}
\end{equation}
To obtain the target sequence $S$, depth-first search is applied to $\mathcal{G}^d$ starting from $v_{\mathrm{root}}$, traversing children in a fixed canonical order. An \texttt{[END]} token is appended after each leaf to mark the end of a root-to-leaf path. For example, a sub-hierarchy containing the two paths $v_{\mathrm{root}} \to A \to D$ and $v_{\mathrm{root}} \to A \to E$ is linearized to $S = [v_{\mathrm{root}},\, A,\, D,\, \texttt{[END]},\, E,\, \texttt{[END]}]$.

For DAG-structured hierarchies, a label with multiple parents appears once per parent path within the sub-hierarchy, and its depth and tree distance are defined with respect to each occurrence's root-to-label path.

The original HiDEC formulation uses parenthesis tokens, i.e., \texttt{(} and \texttt{)}, to bracket each path within the sequence. Following HBM~\citep{SG-HBM}, we omit these delimiters, which shorten the sequence while preserving performance.

\subsection{Training}
\label{appendix:B.2}

At training time, the gold sub-hierarchy sequence $S$ is provided to the model. Self-attention over $S$ uses the ancestral mask $\mathbf{M}$ defined in Eq.(1) of the main paper, restricting each label's context to its root-to-label ancestral path. The decoder additionally cross-attends to the text encoder outputs and produces a hidden state $\mathbf{u}_{v_i}$ for each token $v_i \in S$.

Classification is performed unit by unit, where a unit consists of a parent label $v_i$ (i.e., any non-special token in $S$) and its children $\mathrm{child}(v_i)$ in the entire hierarchy. For each child $v_j \in \mathrm{child}(v_i)$, the prediction score is computed as:
\begin{equation}
    p_{ij} = \sigma\!\left( \mathbf{u}_{v_i}^{\top} \mathbf{W}^{s}\, \mathbf{e}_{v_j} \right),
    \label{eq:score}
\end{equation}
where $\mathbf{e}_{v_j}$ is the label embedding of $v_j$, $\mathbf{W}^{s}$ is a projection matrix, and $\sigma$ is the sigmoid function. The base classification objective is binary cross-entropy averaged over all units in the gold sub-hierarchy:
\begin{equation}
\begin{aligned}
    \mathcal{L}_{\mathrm{bce}} = -\frac{1}{\sum_{i=1}^{M}J_i} \sum_{i=1}^{M} \sum_{j=1}^{J_i} \Big[\, &y_{ij} \log p_{ij} \\
    &+ (1 - y_{ij}) \log(1 - p_{ij}) \,\Big],
\end{aligned}
\label{eq:bce}
\end{equation}
where $M$ is the number of parent units in $V^d$, $J_i = |\mathrm{child}(v_i)|$, and $y_{ij} = \mathds{1}[v_j \in V^d]$.

In our work, we also use the HBM loss~\citep{SG-HBM} as another base objective because it is designed to mitigate label imbalance in HTC.

\subsection{Inference: Recursive Hierarchy Decoding}
\label{appendix:B.3}

At inference time, the predicted sub-hierarchy is constructed incrementally, starting from $\widehat{\mathcal{G}}^d_0 = (\{v_{\mathrm{root}}\}, \emptyset)$. The decoder expands the predicted sub-hierarchy one level at a time. At each decoding step $p$, the following procedure is performed:
\begin{enumerate}
    \item Linearize $\widehat{\mathcal{G}}^d_p$ into a sub-hierarchy sequence $S_p$ via depth-first search order as in sub-hierarchy linearization section.
    \item Apply the decoder to $S_p$ under the ancestral mask, obtaining hidden states $\mathbf{u}_{v_i}$ for all $v_i \in S_p$.
    \item For each leaf label $v_i \in S_p$, classify each child $v_j \in \mathrm{child}(v_i)$ using the prediction score $p_{ij}$ and a threshold $\tau_{\mathrm{pred}}$. Children with $p_{ij} > \tau_{\mathrm{pred}}$ are added as new leaves of $\widehat{\mathcal{G}}^d_{p+1}$.
\end{enumerate}
This procedure terminates when all leaf labels in $\widehat{\mathcal{G}}^d_{p+1}$ are $\texttt{[END]}$, or in any case after at most $P$ steps, where $P$ is the maximum depth of the global hierarchy. The final predicted label set is:
\begin{equation}
    \widehat{L}^d = \mathrm{leaf}(\widehat{\mathcal{G}}^d_P) \,\cup\, \{\, v_i \mid \texttt{[END]} \in \text{pred-children}(v_i) \,\},
    \label{eq:pred-label}
\end{equation}
i.e., labels at the leaves of the predicted sub-hierarchy together with internal labels whose predicted children include the $\texttt{[END]}$ token.

The recursive scheme has two key properties: (i) all parent-child classifications at the same depth share a single decoder forward pass, so the per-step cost depends only on the current sub-hierarchy size, not on $|V|$; and (ii) the number of decoding steps is bounded by hierarchy depth $P$. Consequently, both training and inference scale independently of the total label count, enabling HiDEC and HiCroN to operate on large hierarchies such as EURLEX57K.
\section{Extended Implementation Details}
\label{appendix:C}

\paragraph{Codebase and reproduction protocol}
Our implementation is built on the official HBM codebase~\citep{SG-HBM}, which extends the HiDEC codebase~\citep{SG-HiDEC}. The data preprocessing, training loop, and evaluation procedures are kept unchanged. HiDEC and HBM results marked as ``our implementation'' in Table 2 of the main paper are reproduced under the same framework, rather than copied from the original papers. This protocol ensures that improvements attributed to HiCroN are not confounded by differences in implementation infrastructure, while minor deviations from originally reported scores can be attributed to run-to-run variance.

\begin{table*}[t]
\centering
\begin{subtable}[t]{\textwidth}
\centering
\small
\setlength{\tabcolsep}{4pt}
\begin{tabular}{l cccccc}
\toprule
\multirow{2}{*}{Dataset} & \multicolumn{2}{c}{Micro-F1} & \multirow{2}{*}{$p$} & \multicolumn{2}{c}{Macro-F1} & \multirow{2}{*}{$p$} \\
\cmidrule(lr){2-3} \cmidrule(lr){5-6}
& HiDEC & HiCroN & & HiDEC & HiCroN & \\
\midrule
NYT       & 80.29$_{\pm0.12}$ & \textbf{80.50}$^{**}_{\pm0.15}$ & 0.0029 & 70.17$_{\pm0.22}$ & \textbf{70.29}$_{\pm0.29}$ & 0.2854 \\
EURLEX57K & 74.52$_{\pm0.23}$ & 74.39$_{\pm0.28}$ & 0.8463 & 27.17$_{\pm0.33}$ & 26.25$_{\pm0.50}$ & 0.9998 \\
RCV1-v2   & 87.85$_{\pm0.10}$ & \textbf{88.07}$^{**}_{\pm0.08}$ & 0.0003 & 70.91$_{\pm0.15}$ & \textbf{71.34}$^{**}_{\pm0.15}$ & 0.0002 \\
\bottomrule
\end{tabular}
\caption{BERT + BCE}
\label{tab:sig-bert-bce}
\end{subtable}
\vspace{0.8em}
\begin{subtable}[t]{\textwidth}
\centering
\small
\setlength{\tabcolsep}{4pt}
\begin{tabular}{l cccccc}
\toprule
\multirow{2}{*}{Dataset} & \multicolumn{2}{c}{Micro-F1} & \multirow{2}{*}{$p$} & \multicolumn{2}{c}{Macro-F1} & \multirow{2}{*}{$p$} \\
\cmidrule(lr){2-3} \cmidrule(lr){5-6}
& HiDEC & HiCroN & & HiDEC & HiCroN & \\
\midrule
NYT       & 80.31$_{\pm0.19}$ & \textbf{80.83}$^{**}_{\pm0.09}$ & 0.0001 & 70.30$_{\pm0.25}$ & \textbf{70.92}$^{**}_{\pm0.19}$ & 0.0001 \\
EURLEX57K & 75.70$_{\pm0.15}$ & \textbf{76.14}$^{**}_{\pm0.06}$ & 0.0001 & 27.76$_{\pm0.28}$ & \textbf{28.03}$^{*}_{\pm0.19}$ & 0.0156 \\
RCV1-v2   & 87.65$_{\pm0.15}$ & \textbf{87.99}$^{**}_{\pm0.16}$ & 0.0009 & 70.91$_{\pm0.41}$ & \textbf{71.70}$^{**}_{\pm0.21}$ & 0.0002 \\
\bottomrule
\end{tabular}
\caption{BERT + HBM}
\label{tab:sig-bert-hbm}
\end{subtable}
\vspace{0.8em}
\begin{subtable}[t]{\textwidth}
\centering
\small
\setlength{\tabcolsep}{4pt}
\begin{tabular}{l cccccc}
\toprule
\multirow{2}{*}{Dataset} & \multicolumn{2}{c}{Micro-F1} & \multirow{2}{*}{$p$} & \multicolumn{2}{c}{Macro-F1} & \multirow{2}{*}{$p$} \\
\cmidrule(lr){2-3} \cmidrule(lr){5-6}
& HiDEC & HiCroN & & HiDEC & HiCroN & \\
\midrule
NYT       & 81.96$_{\pm0.13}$ & \textbf{82.26}$^{**}_{\pm0.15}$ & 0.0005 & 73.30$_{\pm0.32}$ & \textbf{73.87}$^{**}_{\pm0.18}$ & 0.0002 \\
EURLEX57K & 75.75$_{\pm0.14}$ & \textbf{75.91}$^{**}_{\pm0.11}$ & 0.0046 & 27.84$_{\pm0.25}$ & 27.78$_{\pm0.17}$ & 0.8077 \\
RCV1-v2   & 88.26$_{\pm0.14}$ & \textbf{88.56}$^{**}_{\pm0.09}$ & 0.0002 & 72.33$_{\pm0.41}$ & \textbf{73.06}$^{**}_{\pm0.22}$ & 0.0002 \\
\bottomrule
\end{tabular}
\caption{RoBERTa + HBM}
\label{tab:sig-roberta-hbm}
\end{subtable}
\vspace{0.8em}
\begin{subtable}[t]{\textwidth}
\centering
\small
\setlength{\tabcolsep}{4pt}
\begin{tabular}{l cccccc}
\toprule
\multirow{2}{*}{Dataset} & \multicolumn{2}{c}{Micro-F1} & \multirow{2}{*}{$p$} & \multicolumn{2}{c}{Macro-F1} & \multirow{2}{*}{$p$} \\
\cmidrule(lr){2-3} \cmidrule(lr){5-6}
& HiDEC & HiCroN & & HiDEC & HiCroN & \\
\midrule
NYT       & 82.57$_{\pm0.15}$ & \textbf{82.82}$^{**}_{\pm0.07}$ & 0.0079 & 74.29$_{\pm0.17}$ & \textbf{74.48}$_{\pm0.22}$ & 0.1111 \\
EURLEX57K & 77.34$_{\pm0.15}$ & \textbf{77.60}$^{**}_{\pm0.10}$ & 0.0079 & 29.22$_{\pm0.26}$ & 28.96$_{\pm0.27}$ & 0.8889 \\
RCV1-v2   & 88.68$_{\pm0.28}$ & \textbf{89.00}$^{**}_{\pm0.09}$ & 0.0079 & 72.61$_{\pm0.55}$ & \textbf{73.39}$^{**}_{\pm0.17}$ & 0.0040 \\
\bottomrule
\end{tabular}
\caption{LLaMA + HBM}
\label{tab:sig-llama-hbm}
\end{subtable}
\caption{Detailed results for Table 2 of the main paper. We report mean $\pm$ standard deviation across seeds and exact $p$-values from one-sided Mann-Whitney $U$ tests comparing HiCroN with HiDEC. Bold HiCroN values indicate improvements over HiDEC and $^{*}$/$^{**}$ denote $p<0.05$ / $p<0.01$, respectively.}
\label{tab:8}
\end{table*}

\paragraph{Optimization}
We optimize both backbone settings with AdamW~\citep{Optim-AdamW} using $\beta_1 = 0.9$, $\beta_2 = 0.999$, weight decay of $0.1$, and gradient clipping at norm $1.0$. The learning rate follows a linear warmup over the first $10\%$ of total training steps and linear decay thereafter. Peak learning rates are $5 \times 10^{-5}$ for both settings. We train for up to $50$ epochs with a batch size of $64$, under FP16 mixed precision for the encoder-decoder setting and BF16 mixed precision for decoder-only setting, and select the best checkpoint by validation Micro-F1.

\begin{table*}[t]
\centering
\resizebox{0.6\linewidth}{!}{%
\begin{tabular}{lcccccc}
\toprule
\multicolumn{1}{c}{\raisebox{-1.5ex}[0pt][0pt]{Variant}}
  & \multicolumn{2}{c}{NYT}
  & \multicolumn{2}{c}{EURLEX57K}
  & \multicolumn{2}{c}{RCV1-v2} \\
\cmidrule(lr){2-3}\cmidrule(lr){4-5}\cmidrule(lr){6-7}
  & MiF1 & MaF1 & MiF1 & MaF1 & MiF1 & MaF1 \\
\midrule
HiDEC (baseline)
  & 80.39 & 70.46 & 75.65 & 27.58 & 87.62 & 70.83 \\
 $+$ Cross-path mask
  & 80.22 & 70.25 & 75.63 & 27.78 & 87.72 & 71.10 \\
 $+$ Curriculum NS w/ PPM
  & 80.64 & 70.65 & 76.00 & 27.93 & 88.00 & 71.66 \\
\quad $-$ Curriculum NS
  & 80.66 & 70.65 & 75.66 & 27.80 & 87.53 & 70.80 \\
\quad $-$ PPM
  & 80.77 & 70.78 & 75.87 & 27.87 & 87.89 & 71.54 \\
 $+$ Dual-space CL (\textbf{HiCroN})
  & \textbf{80.84} & \textbf{70.83} & \textbf{76.11} & \textbf{28.03} & 87.99 & \textbf{71.78} \\
\quad $-$ Doc-Hier CL
  & 80.71 & 70.80 & 76.03 & 27.82 & 87.91 & 71.39 \\
\quad $-$ Intra-Hier CL
  & 80.69 & 70.70 & 76.01 & 27.70 & 88.01 & 71.61 \\
\quad $-$ PPM
  & 80.75 & 70.83 & 76.01 & 27.92 & \textbf{88.02} & 71.78 \\
\midrule
\textit{del.} Distance bias
  & 80.64 & 70.71 & 76.00 & 27.83 & - & - \\
\textit{r.p.} Ancestor mask
  & 80.65 & 70.64 & 75.98 & 28.04 & - & - \\
\bottomrule
\addlinespace[2pt]
\multicolumn{7}{@{}c@{}}{\footnotesize NS: Negative Sampling / PPM: Positive Path Masking / CL: Contrastive Learning}
\end{tabular}%
}
\caption{Extended component analysis. ``$+$'' rows indicate cumulative component additions, while ``$-$'' rows indicate leave-one-out ablations from the corresponding cumulative step. \textit{del.} (deletion) and \textit{r.p.} (replacement) rows are variants of the full HiCroN model.}
\label{tab:11}
\end{table*}
\begin{table*}[t]
\centering
\resizebox{0.6\linewidth}{!}{%
\begin{tabular}{lcccccc}
\toprule
\multicolumn{1}{c}{\raisebox{-1.5ex}[0pt][0pt]{$n_t$ ($\alpha_{\text{nyt}}$ / $\alpha_{\text{eurlex}}$ / $\alpha_{\text{rcv}}$)}}
  & \multicolumn{2}{c}{NYT}
  & \multicolumn{2}{c}{EURLEX57K}
  & \multicolumn{2}{c}{RCV1-v2} \\
\cmidrule(lr){2-3}\cmidrule(lr){4-5}\cmidrule(lr){6-7}
  & MiF1 & MaF1 & MiF1 & MaF1 & MiF1 & MaF1 \\
\midrule
$|\textbf{S}|\times0.0$ (0.00 / 0.00 / 0.00)
  & 80.38 & 70.20           & 75.87 & 27.98           & 87.76 & 71.36 \\
$|\textbf{S}|\times0.5$ (0.10 / 0.01 / 0.15)
  & 80.82 & \textbf{70.91}  & 76.03 & 27.98           & \textbf{87.99} & \textbf{71.78} \\
$|\textbf{S}|\times1.0$ (0.20 / 0.02 / 0.20)
  & \textbf{80.84} & 70.83  & \textbf{76.11} & \textbf{28.03} & 87.83 & 71.45 \\
$|\textbf{S}|\times1.5$ (0.25 / 0.03 / 0.25)
  & 80.76 & 70.82           & 76.11 & 27.89           & 87.87 & 70.92 \\
\bottomrule
\end{tabular}%
}
\caption{Extended negative ratio sensitivity.}
\label{tab:12}
\end{table*}
\begin{table*}[t]
\centering
\resizebox{0.75\linewidth}{!}{%
\begin{tabular}{lcccccccccccc}
\toprule
\multicolumn{1}{c}{\raisebox{-1.5ex}[0pt][0pt]{Model}}
  & \multicolumn{4}{c}{NYT}
  & \multicolumn{4}{c}{EURLEX57K}
  & \multicolumn{4}{c}{RCV1-v2} \\
\cmidrule(lr){2-5}\cmidrule(lr){6-9}\cmidrule(lr){10-13}
  & P & R & MiF1 & MaF1 & P & R & MiF1 & MaF1 & P & R & MiF1 & MaF1 \\
\midrule
No Curr     & 81.32 & 80.29 & \underline{80.80} & 70.80 & \textbf{81.77} & 70.56 & 75.75 & 26.86 & \underline{88.63} & 87.51 & \textbf{88.06} & 71.69 \\
Warmup          & \textbf{81.68} & 79.86 & 80.76 & \underline{70.81} & \underline{81.21} & 71.65 & \textbf{76.13} & 27.40 & \textbf{88.68} & 87.32 & 87.99 &  \textbf{71.78}\\
Decay        & 80.40 & \textbf{81.12} & 80.75 & 70.79 & 79.25 & \underline{73.03} & 76.01 & \textbf{28.14} & 88.18 & \textbf{87.71} & 87.94 & 71.63 \\
DeWa  & \underline{81.43} & 80.28 & \textbf{80.84} & \textbf{70.83} & 80.69 & 71.81 & 75.99 & 27.47 & 88.52 & 87.49 & \underline{88.00} & \underline{71.68} \\
WaDe  & 80.57 & \underline{80.83} & 80.69 & 70.58 & 79.45 & \textbf{73.04} & \underline{76.11} & \underline{28.03} & 88.18 & \underline{87.70} & 87.94 & 71.51 \\
\bottomrule
\addlinespace[2pt]
\multicolumn{13}{@{}r@{}}{DeWa:Decay-Warmup / WaDe:Warmup-Decay}
\end{tabular}%
}
\caption{Extended curriculum scheduling comparison.}
\label{tab:13}
\end{table*}

\paragraph{Decoder-only adaptation}
In the original encoder-decoder formulation of HiDEC, the document is encoded by a text encoder, while the sub-hierarchy sequence is processed by a separate Transformer decoder that cross-attends to the encoder outputs. To instantiate HiCroN on a decoder-only LLM, we concatenate the document and sub-hierarchy sequences and process them with a single LLaMA backbone \cite{Model-llama}. Given a text token sequence $X = (x_1, \ldots, x_T)$ and a sub-hierarchy sequence $S = (v_1, \ldots, v_L)$, we form the input as $[\, X \,\oplus\, \texttt{[EOS]} \,\oplus\, S \,]$, where the pretrained $\texttt{[EOS]}$ token serves as a separator between the two regions. Attention within this concatenated input is controlled by region-specific masks. The document region $[\, X \oplus \texttt{[EOS]} \,]$ follows LLaMA's standard causal mask. The sub-hierarchy region uses the ancestral mask in HiDEC and the cross-path mask in HiCroN, as defined in Eq.(1) and (2) of the main paper, respectively. Since RoPE encodes linear token order, which does not reflect the tree structure of the sub-hierarchy sequence, we assign a fixed position id of $T+1$ to all sub-hierarchy tokens; this renders RoPE inert within the sub-hierarchy region, as all pairs of sub-hierarchy tokens share identical relative positions. Instead, we retain the level embeddings of HiDEC to encode hierarchical depth, so that structural information is provided solely by the level embeddings, the attention masks, and, in HiCroN, the tree-distance bias.Sub-hierarchy tokens attend to all non-padded text tokens, whereas text tokens are blocked from attending to the sub-hierarchy region to avoid label-side information leakage into document representations. At inference, we preserve the recursive sub-hierarchy expansion procedure, with each expansion step performed as a single forward pass over the concatenated input. This design retains HiDEC's hierarchy-aware attention semantics while removing the need for a separately initialized decoder stack.

\paragraph{Label embedding initialization}
Sub-hierarchy tokens correspond to label-specific embeddings that lie outside LLaMA's pretrained vocabulary and therefore must be introduced during fine-tuning. Because LLaMA-3.2-1B uses a high-dimensional hidden space with $d = 2048$, randomly initialized label embeddings can deviate substantially from the pretrained representation manifold, leading to unstable training. In preliminary experiments, this resulted in slower convergence and lower final performance. To address this, we initialize  each label embedding from its root-to-label path: for each label, the label names along the path from the root to the label are concatenated with "/" as a separator, the resulting string is tokenized with the LLaMA tokenizer, the corresponding pretrained token embeddings are retrieved, and their mean is used as the initial label embedding. This initialization aligns the new label embeddings with the pretrained representation space from the first training step, improving the stability of LoRA fine-tuning in the decoder-only setting.

\paragraph{LoRA configuration}
We apply LoRA \cite{Lora} to the ["q\_proj", "k\_proj", "v\_proj", "o\_proj", "gate\_proj", "up\_proj", "down\_proj"] of LLaMA-3.2-1B with rank $r = 64$ for NYT and RCV1-v2, and $r = 512$ for EURLEX57K. We use the scaling factor $\alpha = 2r$, and dropout $0.05$. All other LLaMA parameters are kept frozen.

\paragraph{Sequence lengths}
Input documents are truncated to $512$ tokens in both the encoder-decoder and decoder-only settings.

\paragraph{Inference}
At inference, the child-classification threshold is set to $\tau_{\mathrm{pred}} = 0.5$ for BCE, following HiDEC. For HBM, we use its learnable bounds as thresholds.

\paragraph{Infrastructure}
All experiments are conducted on NVIDIA RTX A6000 GPUs, each with $48\,\mathrm{GB}$ of memory. In the encoder-decoder setting, we use a single GPU for all datasets. In the decoder-only setting, we use $8$ GPUs for all three datasets. All models are implemented in PyTorch, and all pretrained language models are obtained from HuggingFace: \textit{google-bert/bert-base-uncased}, \textit{FacebookAI/roberta-base}, and \textit{meta-llama/Llama-3.2-1B}.

\paragraph{Evaluation for Table 3}
Baseline hierarchy-aware F1 scores in Table 3 of the main paper are taken from the original papers. Since none of them report hierarchy-aware F1 on EURLEX57K, we omit this dataset from Table 3.
\section{Statistical Significance and Variance}
\label{appendix:D}

Table~\ref{tab:8} reports per-seed statistics for the main results in Table 2 of the main paper. For each (LM, base objective) configuration, we report mean ± standard deviation across seeds and $p$-values from one-sided Mann-Whitney $U$ tests comparing HiCroN with HiDEC. Because HiDEC and HiCroN are trained with independent random seeds, we use the independent-samples form of the test. We adopt one-sided tests, as HiCroN is designed as a direct improvement over HiDEC, yielding the pre-specified directional hypothesis that HiCroN outperforms HiDEC. Sample sizes are $n=10$ for the BERT- and RoBERTa-based settings and $n=5$ for the LLaMA-based settings.
\section{Extended Analysis Results}
\label{appendix:F}
Tables \ref{tab:11}-\ref{tab:13} extend the analysises in the main paper to RCV1-v2. While the main paper presents analysis results on NYT and EURLEX57K, we additionally include RCV1-v2 here for completeness.

\begin{table}[t]
\centering
\resizebox{\columnwidth}{!}{%
\begin{tabular}{llrrrrr}
\toprule
Dataset & Model & PLM & Task & Total & GPU-h & Ratio \\
\midrule
\multirow{2}{*}{NYT}
  & HiDEC  & \multirow{6}{*}[-0.7ex]{110.0M} & 19.6M & 129.6M & 3.08 & $\times$1.00 \\
  & HiCroN & & 23.2M & 133.2M & 4.23 & $\times$1.37 \\
\cmidrule{1-2}\cmidrule{4-7}
\multirow{2}{*}{EURLEX57K}
  & HiDEC  & & 23.0M & 133.0M & 6.05 & $\times$1.00 \\
  & HiCroN & & 26.5M & 136.5M & 8.13 & $\times$1.34 \\
\cmidrule{1-2}\cmidrule{4-7}
\multirow{2}{*}{RCV1-v2}
  & HiDEC  & & 19.6M & 129.6M & 3.29 & $\times$1.00 \\
  & HiCroN & & 23.1M & 133.1M & 4.08 & $\times$1.24 \\
\bottomrule
\end{tabular}}
\caption{Computational costs under the BERT backbone with HBM. PLM, Task, and Total denote the number of pretrained language model parameters, task-specific parameters, and total parameters, respectively. GPU-h denotes the total wall-clock time for training, validation, and inference, measured on a NVIDIA RTX A6000 GPU with a batch size of 64. Ratio denotes the GPU hours of HiCroN relative to HiDEC under the same setting. The overhead stems entirely from training: inference cost is identical for both models.}
\label{tab:cost_bert}
\end{table}

\section{Computational Cost}
Table \ref{tab:cost_bert} compares the computational costs of HiCroN and HiDEC under the BERT backbone with HBM. HiCroN leaves the pretrained language model unchanged and introduces only a small number of additional task-specific parameters, resulting in a marginal increase in total model size across all benchmarks. The training cost increases moderately because negative sampling increases the sub-hierarchy sequence length for each instance. Importantly, this overhead is confined to training: at inference time, HiCroN follows the same decoding procedure as HiDEC and therefore the inference cost is identical.

\section{Limitations}
Despite improvements over HiDEC across benchmarks and backbones, this paper has the following limitations.

First, our decoder-only experiments use LLaMA-3.2-1B with LoRA due to compute constraints. Whether HiCroN's gains persist with larger decoder-only backbones remains an open question.

Second, although HiCroN does not require full-hierarchy computation at either training or inference, our experiments cover hierarchies up to 4,271 labels. Validating the framework at extreme scales such as MeSH indexing lies beyond the scope of this work.

Finally, HiCroN introduces additional hyperparameters beyond those of HiDEC. In particular, the curriculum schedule requires per-dataset and per-backbone tuning because its optimal schedule depends on dataset-specific properties such as negative pool size and label distribution. The schedule family we consider also fixes its non-peak points at zero; alternatives with non-zero start or end values may yield finer control over the precision-recall trade-off observed in our analysis, but they are not explored here.
\section{Case Study: Cross-Path Attention on a Multi-Path Document}
\label{appendix:E}

To complement the aggregate statistics in Table 7 of the main paper, we present a qualitative example illustrating how cross-path attention helps HiCroN suppress false positives. We select a multi-path document from the NYT validation set whose content is thematically diverse and whose gold sub-hierarchy spans three parallel paths under two distinct top-level labels, ``\texttt{News}'' and ``\texttt{Classifieds}''.

Table~\ref{tab:9} shows selected excerpts from this document, a business news article on IBM's quarterly earnings covering the technology industry, financial performance, and business strategy. Correspondingly, the gold sub-hierarchy spans two paths under ``\texttt{News}'' (``\texttt{News/Business}'' and ``\texttt{News/Technology}'') and one path under ``\texttt{Classifieds}'' (``\texttt{Job Categories/Technology, Telecommunications and Internet}''). As reported in Table~\ref{tab:10}, HiDEC correctly predicts all three gold leaves but additionally introduces ``\texttt{Banking, Finance and Insurance}'' as a second Job Category, a false positive plausibly induced by the article's dense financial vocabulary and explicit references to investment firms. HiCroN matches the gold set exactly.

\begin{figure*}[!thbp]
\centering
\includegraphics[width=\textwidth]{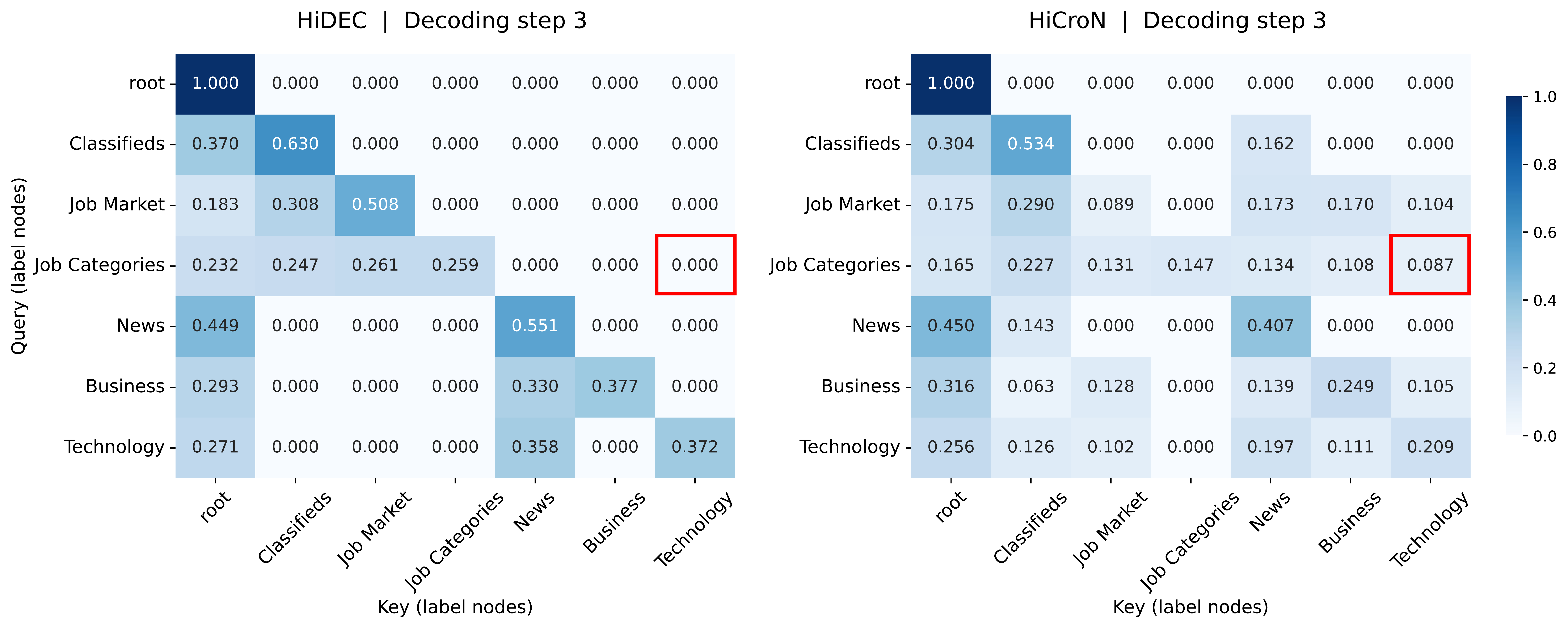}
\caption{Layer-averaged hierarchy-aware self-attention at Level 3 for the case study document. \textbf{Left}: HiDEC under the ancestral mask. The cell relating ``\texttt{Job Categories}'' to ``\texttt{News/Technology}'', highlighted in red, is exactly zero because the ancestral mask blocks attention across parallel paths. \textbf{Right}: HiCroN under the cross-path mask. The same cell now carries non-zero attention mass, enabling ``\texttt{Job Categories}'' to incorporate the article's classification under ``\texttt{News/Technology}'' when predicting its own children. Additional cross-path attention is also observed elsewhere, such as ``\texttt{News}''$\rightarrow$``\texttt{Classifieds}'' and ``\texttt{Technology}''$\rightarrow$``\texttt{Classifieds}''.}
\label{fig:3}
\end{figure*}

Figure~\ref{fig:3} compares the layer-averaged self-attention of HiDEC and HiCroN at Level 3, the decoding step that produces the Level-4 predictions in which the false positive arises. Under HiDEC's ancestral mask, the ``\texttt{Job Categories}''$\rightarrow$``\texttt{News/Technology}'' cell is exactly zero because the mask blocks attention across parallel paths. Lacking this cross-path signal, the decoder relies on local lexical evidence: the article's dense financial vocabulary and references to investment firms pull ``\texttt{Job Categories}'' toward the spurious ``\texttt{Banking, Finance and Insurance}'' prediction.

Under HiCroN's cross-path mask, the same cell carries non-trivial attention mass, and ``\texttt{Job Categories}'' additionally attends to ``\texttt{News/Business}'' and ``\texttt{News}''. Additional cross-path attention is also observed in the reverse direction, with ``\texttt{News}'' and ``\texttt{News/Technology}'' attending back to ``\texttt{Classifieds}''. This bidirectional flow grounds ``\texttt{Job Categories}'' in the article's classification under ``\texttt{News}'' rather than its surface financial vocabulary, suppressing the false positive while preserving the correct ``\texttt{Technology, Telecommunications and Internet}'' prediction.

This example suggests that the cross-path attention underlying the aggregate gains in Table 7 of the main paper can play a complementary role beyond label recovery: it may also suppress false positives by encouraging consistency between parallel paths when the document supports a coherent cross-path interpretation.

\begin{table*}[t]
\centering
\small
\begin{tabular}{p{\textwidth}}
\toprule
Document excerpts of ID:1643229 \\
\midrule
\textbf{\textit{[Technology content]}} \\
I.B.M., the world's largest supplier of information technology services and computers, reported strong quarterly results yesterday as it continued to gain ground among business customers. \ldots I.B.M.'s strongest sales gain by industry sector was in telecommunications, with quarterly revenue up 10 percent to \$2.5 billion. \ldots Today, I.B.M. is looking for growth in its big services and software businesses. \\[4pt]\\
\textbf{\textit{[Financial content]}} \\
The results surpassed Wall Street's expectations in both sales and profit, with fourth-quarter earnings reaching \$3 billion for the first time in the company's history. \ldots The company reported earnings of \$1.80 a share, and earnings from continuing operations of \$1.81, a 16 percent increase from the quarter a year earlier. \ldots ``I.B.M. got a lot of things right, and is continuing to gain share in a number of key areas,'' said Laura Conigliaro, an analyst at Goldman Sachs \& Company, who has a buy recommendation on I.B.M. stock. \\[4pt]\\
\textbf{\textit{[Business strategy]}} \\
I.B.M., Mr. Loughridge said, continues to benefit from a strategy that emphasizes supplying corporate customers with packages of technology, hardware, software and services, instead of selling them individual products. \ldots The company spent \$2 billion last year on 14 niche acquisitions in the software and services field. \\
\bottomrule
\end{tabular}
\caption{Selected excerpts from the case study document ID 1643229 from the NYT Annotated Corpus. The excerpts illustrate the document's dual coverage of technology and financial content.}
\label{tab:9}
\end{table*}

\begin{table*}[t]
\centering
\small
\resizebox{\textwidth}{!}{%
\begin{tabular}{lccc}
\toprule
Leaf path & Gold & HiDEC & HiCroN \\
\midrule
\texttt{Top/Classifieds/Job Market/Job Categories/Technology, Telecommunications and Internet} & \checkmark & \checkmark & \checkmark \\
\texttt{Top/Classifieds/Job Market/Job Categories/Banking, Finance and Insurance} & & \checkmark & \\
\texttt{Top/News/Business} & \checkmark & \checkmark & \checkmark \\
\texttt{Top/News/Technology} & \checkmark & \checkmark & \checkmark \\
\bottomrule
\end{tabular}}
\caption{Leaf-level predictions for the case study document. \checkmark indicates inclusion, and a blank cell indicates exclusion. Internal nodes are omitted because predictions are path-complete by construction. HiDEC introduces the false positive ``\texttt{Banking, Finance and Insurance}'' (row 2), whereas HiCroN matches the gold set exactly.}
\label{tab:10}
\end{table*}

\end{document}